\RequirePackage{fix-cm}
\documentclass[10pt,twocolumn,letterpaper]{article}
\usepackage[letterpaper,hmargin=.75in,top=.74in,textheight=9.40in,footskip=27pt,columnsep=.28in]{geometry}
\usepackage[T1]{fontenc}
\usepackage{times}
\usepackage{amsmath,amssymb,mathtools}
\usepackage{graphicx,xcolor,microtype}
\usepackage{array,tabularx,makecell,multirow,colortbl,booktabs}
\usepackage{enumitem,caption}
\usepackage{flushend}
\usepackage[numbers,sort&compress]{natbib}
\usepackage{xurl}
\usepackage[breaklinks,colorlinks,bookmarksnumbered,bookmarksopen,bookmarksopenlevel=1]{hyperref}
\usepackage{bookmark}

\newcommand{\TitleFirst}{TriNav-UAV: Benchmarking Task-Dependent Behavior}
\newcommand{\TitleSecond}{in Aerial Vision-Language Navigation}
\newcommand{\AuthorNames}{Jie Qiu, Xun Huang, Linwei Dai, Shijia Zhao, Zhihong Liu, Kezheng Xiong, Weijia Li, Chenyang Fan, Weikang Gu, Chenglu Wen}
\newcommand{\Auth}[2]{\mbox{#1\textsuperscript{#2}}}
\title{\TitleFirst\\\TitleSecond}
\author{%
  \Auth{Jie Qiu}{1*}\quad \Auth{Xun Huang}{1,2*}\quad \Auth{Linwei Dai}{3}\quad
  \Auth{Shijia Zhao}{1}\quad \Auth{Zhihong Liu}{1}\\[2pt]
  \Auth{Kezheng Xiong}{1}\quad \Auth{Weijia Li}{1}\quad \Auth{Chenyang Fan}{1}\quad
  \Auth{Weikang Gu}{1}\quad \Auth{Chenglu Wen}{1\textdagger}}
\newcommand{\Affiliations}{%
  \textsuperscript{1}Fujian Key Laboratory of Urban Intelligent Sensing and Computing, and the Key Laboratory of\\
  Multimedia Trusted Perception and Efficient Computing, Ministry of Education of China, Xiamen University\\[1pt]
  \textsuperscript{2}Zhongguancun Academy\qquad \textsuperscript{3}IFLYTEK CO.LTD.}
\date{}
\definecolor{linkblue}{HTML}{204E78}
\hypersetup{pdftitle={\TitleFirst\space\TitleSecond},pdfauthor={\AuthorNames},allcolors=linkblue}
\makeatletter
\renewcommand{\maketitle}{%
  \begingroup\centering
  {\fontsize{17.5}{20.5}\selectfont\bfseries\@title\par}
  \vspace{9pt}
  {\fontsize{12}{14.5}\selectfont\@author\par}
  \vspace{5pt}
  {\fontsize{10}{11.5}\selectfont\Affiliations\par}
  \endgroup}
\makeatother

\setlist[itemize]{leftmargin=1.3em,nosep,topsep=3pt,itemsep=2pt}
\makeatletter
\renewcommand{\@seccntformat}[1]{\csname the#1\endcsname.\hspace{.45em}}
\renewcommand{\section}{\@startsection{section}{1}{\z@}%
  {-10pt plus -2pt minus -2pt}{5pt}{\normalfont\large\bfseries\raggedright}}
\renewcommand{\subsection}{\@startsection{subsection}{2}{\z@}%
  {-8pt plus -1pt minus -1pt}{4pt}{\normalfont\fontsize{11}{13}\selectfont\bfseries\raggedright}}
\renewcommand{\paragraph}{\@startsection{paragraph}{4}{\z@}%
  {-5pt plus -1pt minus -1pt}{-.55em}{\normalfont\normalsize\bfseries}}
\@ifundefined{Gread@transgrouptrue}{}{\let\Gread@transgrouptrue\Gread@transgroupfalse}
\makeatother
\renewenvironment{abstract}
  {\par{\centering\large\bfseries Abstract\par}\vspace{5pt}\noindent\fontsize{10}{11.45}\selectfont\itshape\ignorespaces}
  {\par}
\newcolumntype{L}[1]{>{\raggedright\arraybackslash}m{#1}}
\newcolumntype{C}[1]{>{\centering\arraybackslash}m{#1}}
\newcolumntype{Y}{>{\centering\arraybackslash}X}

\newcommand{\tbh}[1]{\makecell[c]{#1}}
\begin{document}
\raggedbottom
\twocolumn[{%
  \begin{minipage}{\textwidth}
    \maketitle
    \vspace{8.5pt}
    \captionsetup{type=figure}
    \noindent\includegraphics[width=\linewidth]{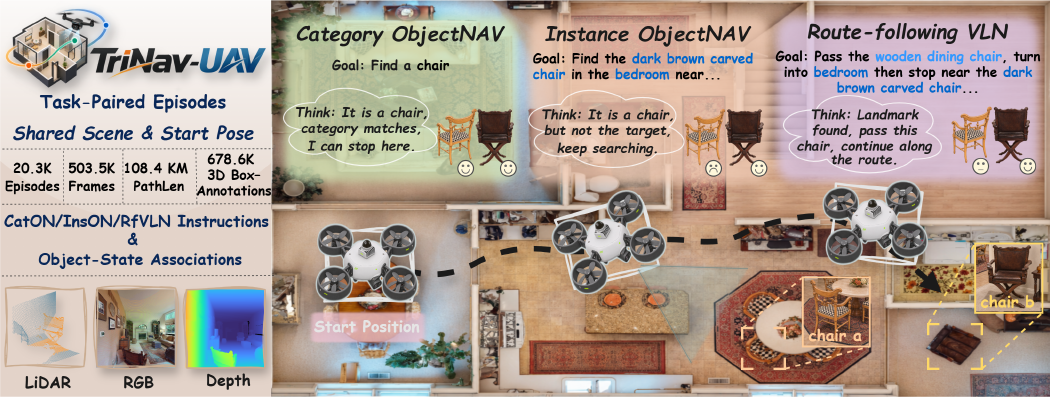}\par
    \caption{\textbf{Same objects, different navigation behaviors.} From the same start pose, CatON accepts either chair, InsON requires leaving chair $a$ to reach chair $b$, and RfVLN uses chair $a$ as a landmark on the way to chair $b$.}
    \label{fig:teaser}
  \end{minipage}\par\vspace{13pt}%
}]

\begin{abstract}
Indoor aerial Vision-and-Language Navigation (Aerial VLN) is a fundamental capability for autonomous drones operating in complex 3D environments. It encompasses three distinct tasks: Category ObjectNav (CatON), Instance ObjectNav (InsON), and Route-following VLN (RfVLN). The same object may play different roles across these tasks, leading to different navigation decisions. However, existing benchmarks typically evaluate these tasks independently in different scenes, making it difficult to disentangle the effects of target semantics from those of scene variations on agent actions. To address this limitation, we introduce \textbf{TriNav-UAV}, a unified benchmark connecting the three tasks through paired trajectories. It provides synchronized front-view RGB-D and omnidirectional LiDAR observations with trajectory-aligned object--state associations. By matching scenes and initial poses across tasks, TriNav-UAV isolates how changing object semantics influence agent actions while physical conditions remain fixed. Behavioral evaluations reveal that agents can identify targets under different task requirements, yet struggle to translate target recognition into task-appropriate navigation decisions. To address this gap, we further introduce HOVER, a framework that leverages complementary RGB-D and LiDAR to derive task-conditioned spatial evidence priors that guide navigation policies. Extensive experiments on unseen scenes show that HOVER improves navigation performance across different architectures. The code and dataset will be publicly released.
\end{abstract}

\section{Introduction}
\label{sec:introduction}
Aerial Vision-and-Language Navigation (Aerial VLN) integrates language and 3D scene understanding with embodied control, enabling unmanned aerial vehicles (UAVs) to follow natural-language instructions~\cite{blukis2018control,blukis2020physical,aerialvln}. This capability underpins key applications such as indoor inspection~\cite{indooruav}, warehouse inventory~\cite{beul2018inventory}, and asset search~\cite{aion,bench_cityavos}. Across these scenarios, navigation is inherently \emph{object-centric}: UAVs operate around numerous objects that act as targets, landmarks, and obstacles~\cite{indooruav,uavon}. Therefore, effective aerial navigation requires the agent to reconcile diverse task demands by adaptively grounding object semantics (Fig.~\ref{fig:teaser}).

Recent benchmarks cover category search~\cite{aion}, instance navigation~\cite{uavon}, and route following~\cite{aerialvln,openfly,indooruav}, thereby advancing navigation policies~\cite{qi2026psc,zhang2025citynavagent} and problem formulations~\cite{fan2023avdn,wu2025aeroduo}.
These benchmarks typically vary the scene, initial pose, and goal specification together. A change in behavior may therefore reflect scene-specific biases or task comprehension. \emph{Can an agent adapt its navigation behavior to suit the varying task requirements within the same 3D scene?}

Answering this question requires probing an agent’s task-dependent visual grounding under consistent conditions, as the same object may serve as either a terminal goal or an en-route cue depending on the instruction. To support this investigation, we introduce \textbf{TriNav-UAV}, an indoor aerial benchmark that unifies Category ObjectNav (CatON), Instance ObjectNav (InsON), and Route-following VLN (RfVLN) through paired trajectories across shared scenes and matched initial UAV poses. Leveraging these cross-task correspondences, our benchmark enables controlled evaluation of goal acceptance, departure from distractors, and route execution as task requirements change. Specifically, the CatON--InsON pairing isolates goal granularity by narrowing targets from a broad category to a designated instance, whereas the InsON--RfVLN pairing probes landmark utility by preserving the endpoint while introducing intermediate objects as route cues.

Beyond task unification, TriNav-UAV pairs synchronized front-view RGB-D and omnidirectional LiDAR observations with trajectory-aligned object--state associations. Specifically, we curate 678.6K association records across approximately 20.3K episodes, capturing object identities, 3D bounding boxes, and linguistic descriptions at each step. These state-level annotations provide continuous object-centric references throughout navigation, enabling fine-grained behavioral analysis without requiring agents to predict 3D bounding boxes at inference time.

\begin{figure}[t]
	\centering
	\includegraphics[width=\linewidth]{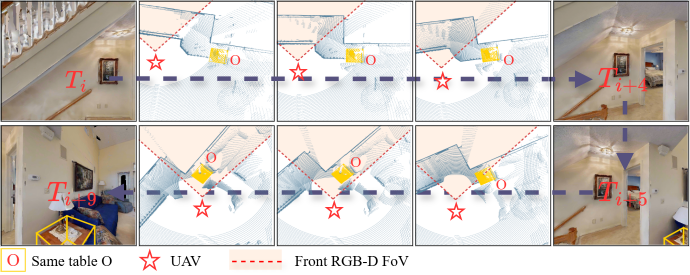}
	\caption{\textbf{LiDAR geometry beyond the camera view.} LiDAR observes table $O$ before it enters the front RGB-D view. Stars mark UAV poses, red dashed lines indicate the camera field of view, and purple arrows show temporal progression.}
	\label{fig:lidar_early_target}
\end{figure}

Building on TriNav-UAV, we evaluate existing aerial navigation backbones through closed-loop testing and task-specific behavioral analyses, uncovering two key limitations. First, while current models can perceive task-relevant objects, they struggle to leverage task-dependent roles to guide navigation decisions, especially when distinguishing terminal goals from en-route landmarks. Second, they frequently fail to follow routes that require visiting intermediate landmarks in a prescribed order. These findings motivate incorporating richer spatial evidence to support both task-dependent object understanding and ordered route execution.

Addressing this need requires looking beyond the narrow visual perception of existing backbones. While front-view RGB-D provides essential appearance and depth cues, its restricted field of view (FoV) limits spatial context during sequential maneuvers; in contrast, omnidirectional LiDAR captures surrounding 3D geometry well beyond the camera’s blind spots (Fig.~\ref{fig:lidar_early_target}). Although TriNav-UAV’s synchronized streams enable us to study these complementary modalities, effectively exploiting their synergy requires extracting task-relevant spatial evidence rather than naively fusing raw sensor inputs. To this end, we introduce \textbf{HOVER}, a framework that derives spatial evidence priors from paired RGB-D and LiDAR observations. Guided by trajectory history and language instructions, HOVER enhances both perception and decision-making across existing navigation backbones. Extensive evaluations across closed-loop flight and behavioral diagnostics confirm HOVER’s gains in navigation performance and task adaptation, while matched sensor comparisons further verify the substantial contribution of panoramic LiDAR geometry.

We make three contributions.
\begin{itemize}
\frenchspacing
\item \textbf{Task-Paired Benchmark.} We introduce TriNav-UAV, a task-paired indoor Aerial VLN benchmark connecting CatON, InsON, and RfVLN through paired trajectories across shared scenes and initial poses, enabling systematic evaluation of task-dependent navigation behavior.

\item \textbf{Fine-Grained Behavioral Analysis.} We provide synchronized \mbox{RGB-D} and LiDAR observations with trajectory-aligned object--state associations, enabling fine-grained analysis of visual grounding and navigation execution, as well as the gaps between them.

\item \textbf{Spatial Evidence Guidance.} We propose HOVER, a framework that derives task-conditioned spatial evidence priors from complementary \mbox{RGB-D} and LiDAR streams, leveraging navigation history and task instructions to enhance the perception and decision-making of existing backbones.
\end{itemize}

\begin{table*}[t]
\caption{\textbf{Benchmark comparison.} I/O denotes indoor or outdoor environments and R/S denotes real or simulated data capture for perception and execution for navigation. PC denotes a point cloud and DoF denotes degrees of freedom. We list trajectories or episodes, vocabulary size, mean instruction length in words, and published units of 3D supervision.}
\label{tab:benchmarks}
\begingroup
\fontsize{7.7}{9.1}\selectfont
\setlength{\tabcolsep}{2pt}
\setlength{\aboverulesep}{1.3pt}
\setlength{\belowrulesep}{1.3pt}
\renewcommand{\arraystretch}{1.045}
\newcommand{\grouphead}[2]{\multicolumn{#1}{c}{\textit{#2}}\\}
\begin{tabularx}{\textwidth}{@{}L{.168\textwidth}C{.094\textwidth}C{.030\textwidth}C{.038\textwidth}C{.132\textwidth}C{.112\textwidth}*{2}{C{.063\textwidth}}C{.068\textwidth}Y@{}}
\toprule
\textbf{Benchmark} & \textbf{Venue} & \textbf{I/O} & \textbf{R/S} & \textbf{Sensing} & \textbf{Action space} & \textbf{Traj.} & \textbf{Vocab} & \textbf{Length} & \textbf{3D records}\\
\midrule
\grouphead{10}{3D visual grounding and grounded spatial understanding}
Multi3DRefer~\cite{bench_multirefer} & ICCV '23 & I & R & RGB-D / PC & --- & --- & 7.1K & --- & 61.9K\\
CityRefer~\cite{bench_cityrefer} & NeurIPS '23 & O & R & PC & --- & --- & 6.7K & --- & 35.2K\\
EmbodiedScan~\cite{Wang2024EmbodiedScan} & CVPR '24 & I & R & RGB-D & --- & --- & --- & --- & 970K\\
SceneVerse~\cite{bench_sceneverse} & ECCV '24 & I & R+S & PC & --- & --- & --- & --- & 2.5M\\
3EED~\cite{bench_3eed} & NeurIPS '25 & O & R & RGB + LiDAR & --- & --- & --- & --- & 22.4K\\
Anywhere3D v2~\cite{bench_anywhere3d} & NeurIPS '25 & I & R & PC & --- & --- & --- & --- & 2.9K\\
GCoT~\cite{bench_gcot} & ICLR '26 & I & R & RGB-D & --- & --- & --- & --- & 156K\\
Ground3D~\cite{bench_ground3d} & ECCV '26 & I & R & PC / RGB & --- & --- & --- & --- & 2.5M\\
\midrule
\grouphead{10}{Ground-agent vision-language navigation}
R2R~\cite{anderson2018r2r} & CVPR '18 & I & S & RGB & Graph-based & 7.2K & 3.1K & 29 & ---\\
RxR~\cite{ku2020rxr} & EMNLP '20 & I & S & RGB & Graph-based & 14.0K & 7.0K & 129 & ---\\
TouchDown~\cite{bench_touchdown} & CVPR '19 & O & S & RGB & Graph-based & 9.3K & 5.0K & 90 & ---\\
VLN-CE~\cite{krantz2020vlnce} & ECCV '20 & I & S & RGB-D & 2 DoF & 4.5K & 4.3K & 19 & ---\\
OctoNav~\cite{bench_octonav} & CVPR '26 & I & S & RGB & 2 DoF & 45K & --- & --- & ---\\
\midrule
\grouphead{10}{UAV vision-language-action}
UAV-Flow~\cite{bench_uavflow} & NeurIPS '25 & O & R+S & RGB & 6 DoF & 40.8K & 0.3K & 9 & ---\\
IndoorUAV-VLA~\cite{indooruav} & AAAI '26 & I & S & RGB-D & 4 DoF & 34.9K & 2.2K & 15 & ---\\
HUGE-Bench~\cite{bench_huge} & ECCV '26 & O & S & RGB-D & 4 DoF & 6.2K & --- & --- & ---\\
\midrule
\grouphead{10}{UAV object-goal navigation}
UAV-ON~\cite{uavon} & ACM MM '25 & O & S & RGB-D & 4 DoF & 11.0K & --- & --- & ---\\
CityAVOS~\cite{bench_cityavos} & AAAI '26 & O & S & RGB-D & --- & 2.4K & --- & --- & ---\\
\midrule
\grouphead{10}{UAV vision-language navigation}
AerialVLN~\cite{aerialvln} & ICCV '23 & O & S & RGB-D & 4 DoF & 8.4K & 4.5K & 83 & ---\\
AVDN~\cite{fan2023avdn} & ACL Fds. '23 & O & S & RGB & 3 DoF & 6.3K & 3.3K & 89 & ---\\
OpenUAV~\cite{openuav} & ICLR '25 & O & S & RGB-D & 6 DoF & 12.1K & 10.8K & 104 & ---\\
CityNav~\cite{bench_citynav} & ICCV '25 & O & S & RGB & 4 DoF & 32.6K & 6.4K & 26 & ---\\
OpenFly~\cite{openfly} & ICLR '26 & O & S & RGB & 4 DoF & 100K & 15.6K & 59 & ---\\
IndoorUAV-VLN~\cite{indooruav} & AAAI '26 & I & S & RGB-D & 4 DoF & 16.0K & 3.9K & 112 & ---\\
\midrule
\rowcolor{black!5}\textbf{TriNav-UAV (ours)} & --- & \textbf{I} & \textbf{S} & \textbf{RGB-D+LiDAR} & \textbf{4 DoF} & \textbf{20.3K} & \textbf{3.6K} & \textbf{102} & \textbf{678.6K}\\
\bottomrule
\end{tabularx}
\endgroup
\end{table*}

\section{Related Work}
\label{sec:related}
\paragraph{Aerial embodied navigation benchmarks.}
Ground-based VLN benchmarks study instruction following on navigation graphs~\cite{anderson2018r2r,ku2020rxr} and in continuous environments~\cite{krantz2020vlnce}. Outdoor benchmarks, including AerialVLN~\cite{aerialvln}, CityNav~\cite{bench_citynav}, OpenUAV~\cite{openuav}, and OpenFly~\cite{openfly}, diversify flight scenarios, whereas IndoorUAV~\cite{indooruav} addresses multi-room navigation and AION~\cite{aion} and UAV-ON~\cite{uavon} investigate indoor and outdoor object search, respectively. GOAT-Bench~\cite{khanna2024goat} varies the goal modality across targets, UniGoal~\cite{unigoal} unifies category, image, and text goals, and SAME~\cite{zhou2025same} learns a shared policy for goal search and instruction following. TriNav-UAV complements this task coverage with matched scenes and initial poses, enabling paired evaluation of changing goal validity and route requirements.

\paragraph{Spatial perception and object-level grounding.}
Embodied navigation requires both spatial evidence acquired online and consistent associations between language and physical objects~\cite{scanrefer}. Language-queryable maps fuse features across views~\cite{Huang2023VLMaps,Jatavallabhula2023ConceptFusion}, while scene graphs represent object relations~\cite{Gu2024ConceptGraphs}. Camera--LiDAR fusion~\cite{Vora2020PointPainting} supports odometry and mapping~\cite{Shan2021LVISAM,Zheng2025FASTLIVO2}.
OpenUAV~\cite{openuav} benchmarks language-guided aerial object search with multi-view visual observations. Other work aggregates multiple views~\cite{Huang2022MVT}, estimates the speaker's viewpoint~\cite{Shi2024Viewpoint}, or links egocentric RGB-D to 3D boxes and language~\cite{Wang2024EmbodiedScan}. MTU3D~\cite{mtu3d} and D3D-VLP~\cite{d3d} connect 3D grounding with embodied exploration and navigation. TriNav-UAV links online RGB-D and LiDAR observations to object--state associations for behavioral evaluation.

\paragraph{Geometry-aware navigation and evaluation.}
Navigation policies combine local perception with global graph planning~\cite{chen2022duet}, predict actions from video~\cite{chen2021hamt} as in NaVid~\cite{navid}, or use aerial Vision-Language-Action (VLA) models~\cite{openfly,indooruav}. VLFM~\cite{vlfm} uses depth-based frontier maps, 3D Gaussian Map~\cite{gaussianmap} integrates geometry and semantics, and 3D-Mem~\cite{Yang2025ThreeDMem} retrieves scene memories. LookasideVLN~\cite{lookasidevln} models directional landmark relations for aerial navigation. Behavioral evaluations probe visual cue use~\cite{hu2019looking}, responses to instruction edits~\cite{vlnbehave}, and navigation skills~\cite{wang2024navnuances}. Path-fidelity metrics assess adherence to the instructed route~\cite{jain2019r4r,ilharco}. We extend behavioral evaluation to paired aerial tasks and use HOVER to study history- and instruction-conditioned geometric guidance.

Table~\ref{tab:benchmarks} compares the sensing modalities, action spaces, and annotations available across these benchmark families. TriNav-UAV combines synchronized RGB-D and LiDAR with a shared starting pose for three tasks. This pairing lets us examine how a policy responds to a change in the instruction while controlling for the scene and the initial view.


\begin{figure*}[t]
\centering
\includegraphics[width=\linewidth]{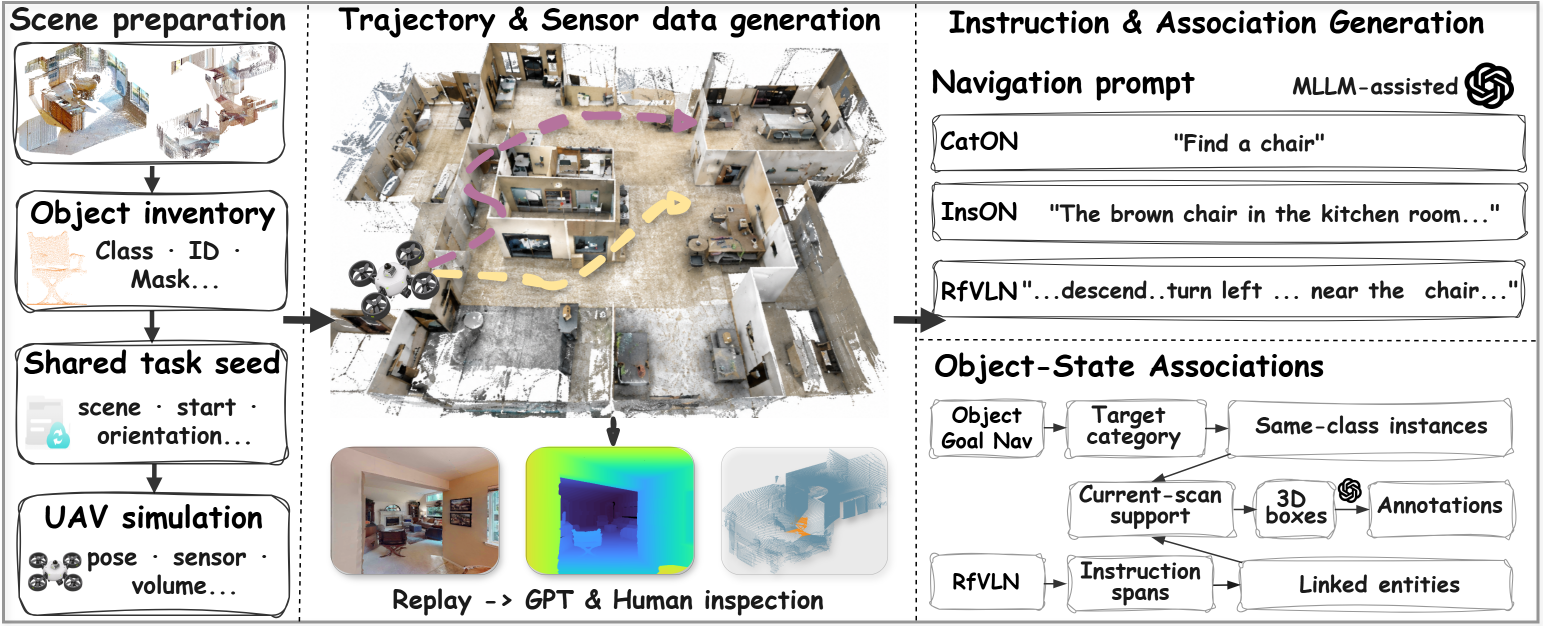}
\caption{\textbf{TriNav-UAV data generation pipeline.} Shared task configurations define paired navigation tasks, reference trajectories provide synchronized multimodal observations, and task instructions with object--state annotations link language to physical objects. Source 3D boxes are used for annotation and evaluation, not as navigation inputs.}
\label{fig:benchmark}
\end{figure*}

\section{The TriNav-UAV Benchmark}
\label{sec:benchmark}

Figure~\ref{fig:benchmark} shows how we pair tasks, generate reference trajectories, and link instructions to objects in synchronized observations.

\subsection{Task-Paired Navigation Formulation}
\label{sec:task_formulation}
To enable direct comparisons of navigation behavior under different task requirements, we formulate CatON, InsON, and RfVLN under a shared continuous state--action setting, while explicitly distinguishing their goal validity and route constraints. An indoor scene $\mathcal{M}$ consists of a set of persistent physical objects $\mathcal{O}=\{o_k\}_{k=1}^{K}$, each associated with a semantic category and source 3D geometry. The UAV navigates with 4-DoF control, comprising 3D translation and yaw rotation, and its state is represented as $s_t=(\mathbf{p}_t,\psi_t)$. A navigation task is defined by the scene $\mathcal{M}$, initial pose $s_0$, language instruction $q$, and task requirements $\mathcal{T}$.

Let $\mathcal{S}_{\mathrm{free}}$ denote the set of collision-free UAV states, and $\mathcal{G}(o)$ the set of UAV terminal states accepted as reaching object $o$. The three tasks differ in how their language instructions specify valid goals and, where applicable, intermediate navigation requirements.

\paragraph{Category ObjectNav.} Given a category $c$, the agent may terminate at any eligible instance in $\mathcal{O}_c$~\cite{batra2020objectnav,chaplot2020semexp}, yielding the valid goal set $\mathcal{G}_{C}(c)=\bigcup\nolimits_{o\in\mathcal{O}_c}\mathcal{G}(o)$.

\paragraph{Instance ObjectNav.} Instance navigation can specify targets by image~\cite{krantz2023instanceimagenav} or description~\cite{qi2020reverie,zhu2021soon}. InsON uses language to designate an instance $o^*\in\mathcal{O}_c$ by its appearance and spatial context. Its valid goal set is restricted to $\mathcal{G}_{I}=\mathcal{G}(o^*)\subseteq\mathcal{G}_{C}(c)$, requiring the agent to distinguish same-category objects as in 3D referring-expression grounding~\cite{Achlioptas2020ReferIt,Zhao2021ThreeDVG}.

\paragraph{Route-following VLN.} RfVLN retains the designated endpoint $\mathcal{G}_{I}$ while additionally specifying an ordered set of route requirements $\mathcal{R}(q)$ involving intermediate landmarks, passages, and flight maneuvers, thereby considering both terminal goal attainment and adherence to the instructed route~\cite{jain2019r4r,ilharco}.

Building on these definitions, we establish two complementary task correspondences (Fig.~\ref{fig:teaser}). CatON--InsON changes goal validity within a shared category, whereas InsON--RfVLN preserves the designated endpoint while introducing route requirements. Each corresponding group shares the physical scene and initial UAV pose. CatON has its own category reference trajectory, while InsON and RfVLN share an instance reference trajectory. This setup enables direct comparisons of navigation behavior across task requirements under the same scene and initial pose.

\subsection{Dataset Composition and Splits}
\label{sec:dataset_analysis}
TriNav-UAV contains \textbf{6,772} matched groups across \textbf{271} source scenes. Each group contributes one CatON, one InsON, and one RfVLN episode. InsON and RfVLN share a reference path but differ in their instructions and object--state associations. We assign each scene and all its trajectories, instructions, and object records to a single split (Table~\ref{tab:splits}). The reference trajectories cover \textbf{108.4\,km} of flight and provide \textbf{503.5K} synchronized observation frames.

\begin{table}[tb]
\caption{\textbf{Scene-disjoint splits.} Each matched group contains three episodes, one per task.}
\label{tab:splits}
\small\centering
\renewcommand{\arraystretch}{1.06}
\begin{tabular*}{\linewidth}{@{\extracolsep{\fill}}lrrr@{}}
\toprule
Split & Scenes & Groups & Episodes\\
\midrule
Training   & 184 & 5,264 & 15,792\\
Validation &  40 &   802 &  2,406\\
Test       &  47 &   706 &  2,118\\
\midrule
Total      & 271 & 6,772 & 20,316\\
\bottomrule
\end{tabular*}
\end{table}

\paragraph{Target categories and instances.}
The dataset contains 5,746 target object instances spanning 15 semantic categories: \emph{bed}, \emph{cabinet}, \emph{chair}, \emph{pillow}, \emph{plant}, \emph{sink}, \emph{sofa}, \emph{table}, \emph{toilet}, \emph{tv\_monitor}, \emph{picture}, \emph{lamp}, \emph{shelf}, \emph{mirror}, and \emph{trashcan}. The \textbf{678.6K} object--state associations count distinct box--text records linked to observation states.

\begin{figure*}[t]
\centering
\includegraphics[width=\textwidth]{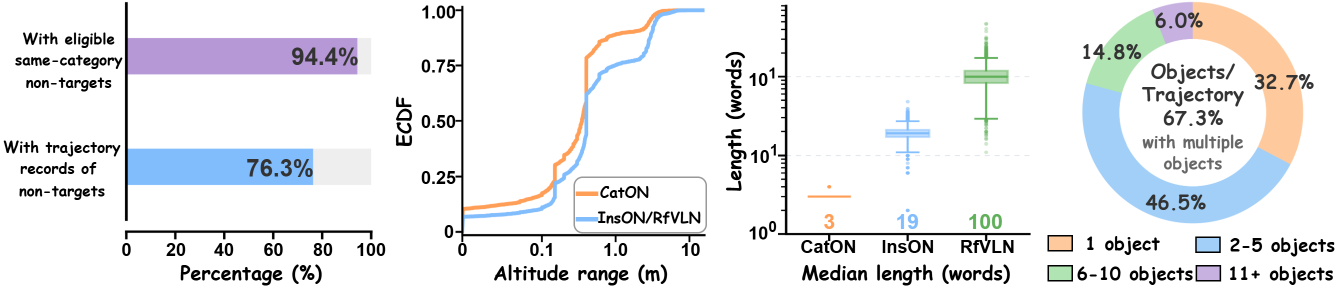}
\caption{\textbf{TriNav-UAV benchmark characteristics.} From left to right: same-category non-targets and their trajectory records in InsON, reference trajectory altitude ranges (ECDF stands for empirical cumulative distribution function), instruction lengths, and annotated objects per trajectory.}
\label{fig:dataset}
\end{figure*}

\paragraph{Task and trajectory diversity.}
Figure~\ref{fig:dataset} shows median instruction lengths of \textbf{3}, \textbf{19}, and \textbf{100 words} for CatON, InsON, and RfVLN, respectively. Among InsON tasks, \textbf{94.4\%} contain eligible same-category non-target objects, while \textbf{76.3\%} have corresponding object--state records of these non-targets along their reference sequences. The trajectories also exhibit varied altitude ranges, while \textbf{67.3\%} contain multiple distinct annotated objects.

\subsection{Sensors and UAV Configuration}
\label{sec:reference_observations}
We use HM3D~\cite{ramakrishnan2021hm3d} and MP3D~\cite{chang2017matterport3d} scenes in Habitat~\cite{savva2019habitat}. We store each task configuration with its reference trajectory, UAV poses, and synchronized observations. Policies receive the instruction and permitted current and historical observations, which the executor updates after each action. We use full scene geometry and reference information only for offline construction and evaluation.

\paragraph{Multimodal observations.}
A front-facing camera provides RGB images and metric depth. Omnidirectional LiDAR captures geometry beyond the camera's field of view (Fig.~\ref{fig:lidar_early_target}). Our simulated omnidirectional LiDAR is synthesized in Habitat~\cite{savva2019habitat} from eight depth views spaced $45^\circ$ apart, each with a $90^\circ$ horizontal field of view. Each scan is projected onto a $128 \times 1{,}024$ angular grid covering $360^\circ$ horizontally and $-35^\circ$ to $+52^\circ$ vertically, with a valid range of $0.1$--$12\,\mathrm{m}$. The sensor is mounted at $[0, 0, 0.14]\,\mathrm{m}$ in the body forward-left-up (FLU) frame with orientation $R_{BL}=R_y(20^\circ)$. LiDAR scans are recorded at $2\,\mathrm{Hz}$ and synchronized with the forward-view RGB-D observations.

\paragraph{UAV model and collision checking.}
Reference trajectories are generated with a simulated Q250 UAV~\cite{fastdrone250}. We use an upright capped cylinder as its geometric collision proxy. All bounds are relative to the body origin in the FLU frame. The nominal body cylinder specified by the metadata has radius 0.205\,m and vertical bounds $z\in[-0.10,0.20]$\,m. The planning envelope uses radius 0.240\,m and $z\in[-0.15,0.25]$\,m, adding 3.5\,cm radially and 5\,cm above and below the nominal body. LiDAR-based hard-collision detection uses radius 0.205\,m and $z\in[-0.15,0.25]$\,m. It samples each motion segment at intervals of at most 0.05\,m and checks whether rendered LiDAR returns enter this detection envelope. Reference trajectories are accepted only with zero detected hard collisions. The motion interface limits the translation norm per step to 0.25\,m and the magnitude of the yaw change to $15^{\circ}$.

\subsection{Paired Task and Trajectory Generation}
\label{sec:trajgen}
The generator takes scene geometry, a NavMesh $N$, a registry of eligible objects, a target category $c$, and generation settings specifying search modes, sampling rules, and retry budgets. Geometry is inflated by the Q250 planning envelope to obtain the free space $F$ for the UAV center.

\paragraph{Task pairing and terminal conditions.}
Let $\mathcal O_c$ contain all eligible instances of category $c$. We exclude empty categories and select a designated instance $o^*\in\mathcal O_c$ before planning. The legal object sets are
\begin{equation}
\label{eq:legal_objects}
\mathcal O_C=\mathcal O_c,\qquad
\mathcal O_I=\mathcal O_{R,\mathrm{end}}=\{o^*\}.
\end{equation}
For pose $s=(\mathbf p,\psi)$, define the terminal predicate
\begin{equation}
\label{eq:generation_goal}
\begin{split}
\operatorname{Hit}(s,\mathcal O)=1\quad\Longleftrightarrow\quad
\exists o\in\mathcal O:\\
d_{\mathrm{surf}}(s,o)\le1.0\,\mathrm m
\;\land\;
v_{\mathrm{front}}(s,o)\ge0.05.
\end{split}
\end{equation}
Here $d_{\mathrm{surf}}$ measures distance from the UAV position to the target surface, and $v_{\mathrm{front}}$ is the fraction of the front-view image occupied by the visible target. We sample a common initial position and yaw $s_0$, excluding collisions, already satisfied goals, and violations of the paired-start requirements. From this same pose, we first plan and validate the InsON trajectory to $\mathcal O_I$, then the CatON trajectory to $\mathcal O_C$. Failure of either branch triggers another sample within the configured budget. RfVLN reuses the accepted InsON trajectory and synchronized observations.

\paragraph{Endpoint candidates and planning order.}
For each $o\in\mathcal O$, we sample terminal positions and yaw angles that satisfy $\operatorname{Hit}(s,\{o\})$, spatial validity, and the configured endpoint filters. We retain candidates topologically connected to $s_0$. Depending on the configured search mode, a reverse multi-source Dijkstra search on a 0.30\,m grid jointly selects a terminal candidate and provides a backup path, or candidates are selected using NavMesh topological distance. For a selected candidate, we first adjust flight altitude along its NavMesh path; if planning validity or fast collision checks fail, we try height-layer dynamic programming along that path. If no path is obtained, we use the Dijkstra backup when available, otherwise the topology-guided 3D A* below. Only the attempted terminal pose is removed before retrying: the legal object set $\mathcal O$ remains unchanged throughout planning and acceptance.

\paragraph{Topology-guided 3D A*.}
The search region expands the horizontal bounding box of the NavMesh reference path by 3.00\,m on each side, with 0.30\,m horizontal node spacing. For endpoint heights $z_{\min}\le z_{\max}$, the height levels are
\begin{equation}
\label{eq:astar_heights}
\begin{split}
\mathcal H=\operatorname{sortunique}\bigl(
\{z_{\min},z_{\max}\}\;\cup\\
\{z_{\max}+0.30k\,\mathrm m:k=1,2,3,4\}\bigr).
\end{split}
\end{equation}
The fallback therefore searches a 3D grid with selected height layers.

\paragraph{Position and edge validity.}
A position is valid only if it lies in $F$ and its horizontal distance to its NavMesh projection is at most 0.28\,m. Since $F$ already accounts for the planning envelope, the center query applies no second inflation or additional body offsets. Each node has eight horizontal neighbors at the same height and vertical neighbors at the immediately adjacent height levels. Every edge is checked at intervals of at most 0.10\,m, with all sampled positions required to be valid; position and edge checks are cached. Exact start and goal positions connect to their nearest grid nodes. These endpoints and grid nodes must be valid, and each short connecting segment is checked at four sampled points.

\paragraph{Search and path recovery.}
Edge costs are Euclidean lengths. The open queue uses
\begin{equation}
\label{eq:astar_priority}
f(n)=g(n)+\|\mathbf p_n-\mathbf p_{\mathrm{goal}}\|_2,
\end{equation}
where $g(n)$ is the best recorded cost from the start node. Valid neighbors are relaxed and their parents updated whenever a lower cost is found. Search ends when the goal node is popped, the queue is empty, or the record budget is reached. If the goal node has a recorded cost, its parent chain yields a candidate path, with the exact endpoints attached and adjacent duplicates removed; otherwise the attempt fails.

\paragraph{Rollout, truncation, and final acceptance.}
We remove redundant waypoints through collision-safe line-of-sight shortcuts, trying the simplified path before the original. Candidates must pass path-shape, length, and fast LiDAR collision filters. Each path is expanded into poses and actions with per-step translation at most 0.25\,m, yaw change at most $15^{\circ}$, and a 0.90\,m look-ahead distance for yaw control, preserving $s_0$. The trajectory is truncated at
\begin{equation}
\label{eq:first_terminal}
t^*=\min\{t:\operatorname{Hit}(s_t,\mathcal O)=1\},
\end{equation}
and a terminal \textsc{stop} is appended. The predicate uses the \emph{full} legal object set, so a CatON reference may stop at an eligible instance other than the one used to select the planning endpoint. The complete retained trajectory then undergoes dense validation using omnidirectional rendered LiDAR and the final collision envelope, sampled at intervals of at most 0.05\,m. Any detected hard collision invalidates the trajectory and triggers another candidate attempt. Accepted records contain the reference trajectory, body-frame expert actions including \textsc{stop}, synchronized front-view RGB-D and omnidirectional LiDAR observations, and collision-check records.

\subsection{Instructions and Object--State Associations}
\label{sec:language_associations}
Although reference trajectories establish physical correspondences, they do not specify whether an encountered object is a goal, distractor, or route landmark under a given instruction. Previous work generates navigation instructions from visual landmarks~\cite{wang2022groundedlandmarks} or trajectories~\cite{wang2023scalevln}, and aligns language to poses~\cite{ku2020rxr}, path segments~\cite{hong2020subinstruction}, or landmark observations~\cite{he2021landmarkrxr}. For task-paired behavioral analysis, we further require these linguistic roles to be linked to persistent object identities and the states at which they are observed. To provide corresponding language supervision, we construct task-specific instructions using scene object information, reference trajectories, and multimodal context, with assistance from multimodal language models~\cite{openai2026gpt61sol}.

CatON instructions specify target categories, while InsON descriptions identify designated instances through appearance and spatial relations. RfVLN instructions describe sequential navigation actions involving landmarks, directional transitions, passages, and destination objects. These different instruction forms establish the linguistic requirements associated with the shared task configurations.

To connect these requirements with the physical navigation process, we further construct trajectory-aligned object--state associations. Each association links a persistent object identity, its source 3D bounding box, and a linguistic description to a corresponding trajectory state, together with available current-scan support information. The associations preserve object identity across observations while retaining the spatial context in which the object is encountered.

Acting as object-level references, these records support process-level analysis of goal acceptance, departure from same-category distractors, and landmark use along navigation trajectories. They further support trajectory-conditioned visual grounding analysis of task-relevant objects at sensor-supported states, enabling the examination of potential gaps between visual grounding and navigation execution without requiring explicit 3D box prediction during navigation.

\paragraph{Replay and instruction quality control.}
Besides automated trajectory and collision checks, we use GPT-6 Astra~\cite{openai2026gpt6astra} to inspect the trajectory replays and generated instructions. First, we check that the replays match the sensor data and look for quality issues like clipping through objects, severe camera shake, or flying too close to the floor or ceiling. Second, we verify that the instructions refer to the right targets, and that the mentioned landmarks, route order, and destinations match the reference path. After this first round of review, the model flags borderline or uncertain samples and passes them to human reviewers.

\begin{figure*}[t]
\centering
\includegraphics[width=\linewidth]{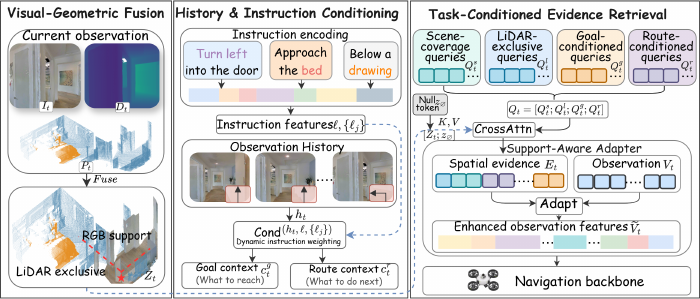}
\caption{\textbf{Overview of HOVER.} RGB-D and LiDAR form a unified spatial representation. Navigation history and task instructions guide evidence retrieval. The selected spatial evidence enhances the observation features of existing navigation backbones.}
\label{fig:agent}
\end{figure*}


\section{HOVER for Aerial Navigation}
\label{sec:agent}
Existing navigation backbones struggle to translate target recognition into task-appropriate decisions due to two coupled limitations: front-view RGB-D cameras miss surrounding 3D context beyond a narrow field of view (Fig.~\ref{fig:lidar_early_target}), and raw perceptual features cannot separate persistent goal constraints from dynamically shifting route cues. Without altering existing policy architectures, we introduce History-Conditioned Visual-Geometric Evidence Retrieval (HOVER) to derive history- and instruction-conditioned spatial evidence priors from complementary RGB-D and LiDAR observations in three stages (Fig.~\ref{fig:agent}).
It first unifies visual appearance and omnidirectional geometry, then resolves task and progress ambiguity through history and instruction conditioning, and finally retrieves and adapts spatial evidence into the backbone's features.

\paragraph{Visual-geometric fusion.}
Instance disambiguation relies on fine-grained appearance from front-view RGB-D, whereas maneuvering through passages and around landmarks requires wide-field 3D geometry from omnidirectional LiDAR, which itself lacks appearance cues. HOVER bridges both modalities by projecting the current RGB image $I_t$, metric depth map $D_t$, and LiDAR scan $P_t$ into a unified spatial representation $Z_t=\operatorname{Fuse}(I_t,D_t,P_t)$, where RGB-supported points bind appearance to 3D geometry and out-of-view returns remain LiDAR-exclusive geometric features.

\paragraph{History and instruction conditioning.}
However, $Z_t$ remains task-agnostic, as identical observations may correspond to a valid target, distractor, or landmark depending on the instruction and flight progress. To encode task intent, an instruction encoder extracts a global objective feature $\ell$ and clause-level features $\{\ell_j\}$ capturing spatial relations and ordered steps. As clause relevance shifts along navigation, a recurrent encoder summarizes historical observations and motions into a history state $h_t$, which dynamically weights the clauses via $(c_t^g,c_t^r)=\operatorname{Cond}(h_t,\ell,\{\ell_j\})$. Here, $c_t^g$ anchors \emph{what to reach}, while $c_t^r$ tracks \emph{what to do next}.

\paragraph{Task-conditioned evidence retrieval.}
HOVER must address two challenges when retrieving evidence from $Z_t$ with $(c_t^g,c_t^r)$. First, querying $Z_t$ with a single vector conflates target and landmark cues with surrounding structural layout and out-of-view geometry. Second, targets or landmarks are often occluded or absent in the current frame; forcing attention to match missing cues introduces spurious priors, while directly overwriting the backbone's observation features risks disrupting its pretrained action policy. To avoid cue conflation, HOVER queries $Z_t$ through four specialized query groups, $Q_t=[Q_t^s;Q_t^l;Q_t^g;Q_t^r]$: goal-conditioned ($Q_t^g$) and route-conditioned ($Q_t^r$) queries retrieve target and active-landmark evidence guided by $c_t^g$ and $c_t^r$, whereas scene-coverage ($Q_t^s$) and LiDAR-exclusive ($Q_t^l$) queries gather surrounding room layout and geometry beyond the camera view.

We append a learned null token $z_{\varnothing}$ to the spatial keys and values in cross-attention~\cite{vaswani2017attention}, formulated as $E_t=\operatorname{CrossAttn}(Q_t,[Z_t;z_{\varnothing}])$, which allows queries without spatial support to dynamically attend to $z_{\varnothing}$ rather than force noisy matches.

Finally, a support-aware adapter integrates the retrieved spatial evidence priors $E_t$ into the backbone's observation features $V_t$ as \mbox{$\widetilde{V}_t=\operatorname{Adapt}(V_t,E_t)$}, selectively enhancing perception where spatial evidence is supported so that existing navigation backbones can translate perception into task-appropriate decisions across goal acceptance, departure from distractors, and ordered route execution.


\section{Experimental Setup and Evaluation}
\label{sec:experiments}
We measure closed-loop navigation on the held-out scenes in Table~\ref{tab:splits}. We also test individual decisions at matched starts and evaluate 3D object grounding along expert paths. These tests separate the ability to localize an object from the decision to stop, fly past it, or follow a specified route.

\subsection{Backbones and Training}
\label{sec:training}
We compare Random and CLIP-H with five navigation backbones, Seq2Seq~\cite{anderson2018r2r}, AerialVLN~\cite{aerialvln}, NaVid~\cite{navid}, IndoorUAV-Agent~\cite{indooruav}, and OpenFly-Agent~\cite{openfly}. We use the scene-disjoint splits in Sec.~\ref{sec:dataset_analysis} for training, validation, and testing. Each closed-loop navigation episode lasts at most 500 steps.

\paragraph{Training setup.}
HOVER-enhanced models start from backbones fine-tuned on TriNav-UAV ($^{*}$ in Table~\ref{tab:navigation}) and train on eight NVIDIA A800 GPUs. With pretrained visual encoders frozen, we jointly train HOVER and policy parameters. Recurrent models update language encoders, fusion layers, and action heads, while large generative backbones are fine-tuned using LoRA~\cite{hu2022lora}. We train for one epoch with two observation prefixes per GPU (global batch size 16), without gradient accumulation. AdamW~\cite{loshchilov2019adamw} uses learning rates of $5\times10^{-6}$ for policy parameters and $10^{-4}$ for HOVER, weight decay 0.01, and gradient clipping at 1.0. We use 3\% linear warmup followed by cosine decay to 10\% of the peak learning rates. Computation uses BF16 mixed precision, with recurrent states maintained in FP32.

\subsection{Closed-Loop Navigation Metrics}
\label{sec:metrics}
For an evaluation set $\mathcal E$, let $\mathbf 1[\cdot]$ denote an indicator and define the mean operator
\begin{equation}
\label{eq:mean}
\mathcal A_{\mathcal E}(f)=\frac{1}{|\mathcal E|}\sum_{e\in\mathcal E}f_e.
\end{equation}
All reported metrics are percentages. The following definitions retain the standard navigation metrics~\cite{anderson2018r2r,indooruav,anderson,ilharco} with our task-specific goal conditions.

\paragraph{Success and oracle success.}
We compute success rate (SR) and oracle success rate (OSR) using the same distance and visibility conditions. Let $b_{e,t}=\operatorname{Hit}(s_{e,t},\mathcal O_e)$ as defined in Eq.~\eqref{eq:generation_goal}. Legal goals comprise category-valid instances for CatON, the designated instance for InsON, and the endpoint for RfVLN. Let $a_{e,t}$ be the executed action, $u_{e,t}$ indicate a valid decoded action, and $T_e$ be the terminal step. Then
\begin{equation}
\label{eq:sr_osr}
\begin{aligned}
S_e &= \mathbf 1[a_{e,T_e}=\textsc{stop},\ u_{e,T_e}=1]b_{e,T_e},\\
O_e &= \max_{0\le t\le T_e}b_{e,t},\\
\mathrm{SR} &= 100\,\mathcal A_{\mathcal E}(S),\quad
\mathrm{OSR}=100\,\mathcal A_{\mathcal E}(O).
\end{aligned}
\end{equation}
OSR credits reaching a valid goal region without requiring a successful terminal \textsc{stop}.

\paragraph{Success weighted by path length.}
For CatON and InsON, let $\ell_e$ be the shortest feasible distance from the start to a valid goal and $p_e$ the executed path length. SPL~\cite{anderson} is
\begin{equation}
\label{eq:spl}
\mathrm{SPL}=100\,\mathcal A_{\mathcal E}\!\left(
S_e\frac{\ell_e}{\max(\ell_e,p_e)}\right).
\end{equation}
On the same set, $0\le\mathrm{SPL}\le\mathrm{SR}\le\mathrm{OSR}\le100$.

\paragraph{Trajectory agreement.}
For RfVLN, let $R_e$ and $P_e$ be the reference and executed 3D position sequences. DTW minimizes the accumulated Euclidean distance over monotone, endpoint-preserving alignments $\omega\in\Omega_e$. With normalization distance $d_{\mathrm{DTW}}>0$,
\begin{equation}
\label{eq:dtw}
\begin{aligned}
D_e &= \min_{\omega\in\Omega_e}\sum_{(i,j)\in\omega}
\|\mathbf r_{e,i}-\mathbf p_{e,j}\|_2,\\
z_e &= \exp\!\left(-\frac{D_e}{|R_e|\,d_{\mathrm{DTW}}}\right).
\end{aligned}
\end{equation}
Here $|R_e|$ is the number of reference positions. Normalized DTW and success-weighted DTW~\cite{ilharco} are
\begin{equation}
\label{eq:ndtw_sdtw}
\begin{aligned}
\mathrm{nDTW} &= 100\,\mathcal A_{\mathcal E}(z),\\
\mathrm{SDTW} &= 100\,\mathcal A_{\mathcal E}(S_ez_e).
\end{aligned}
\end{equation}
Unsuccessful episodes contribute zero to SDTW and remain in the average. Thus, \mbox{$\mathrm{SDTW}\le\min(\mathrm{SR},\mathrm{nDTW})$}.

\begin{table*}[t]
\begingroup
\small
\setlength{\tabcolsep}{1.4pt}
\renewcommand{\arraystretch}{1.0}
\caption{\textbf{Navigation on held-out scenes} (\%, $\uparrow$). $^{*}$ marks backbones fine-tuned on TriNav-UAV. The HOVER rows add our module to these backbones. $\Delta$ reports the change in percentage points. RfVLN SR measures endpoint success. Bold marks the best SR per task.}
\label{tab:navigation}
\begin{tabularx}{\textwidth}{@{}L{.23\textwidth}L{.08\textwidth}*{10}{Y}@{}}
\toprule
\multirow{2}{*}{Base model} & \multirow{2}{*}{Variant} & \multicolumn{3}{c}{CatON} & \multicolumn{3}{c}{InsON} & \multicolumn{4}{c}{RfVLN} \\
\cmidrule(lr){3-5}\cmidrule(lr){6-8}\cmidrule(l){9-12}
 & & SR$\uparrow$ & OSR$\uparrow$ & SPL$\uparrow$ & SR$\uparrow$ & OSR$\uparrow$ & SPL$\uparrow$ & SR$\uparrow$ & OSR$\uparrow$ & nDTW$\uparrow$ & SDTW$\uparrow$ \\
\midrule
Random & Base & 0.71 & 1.27 & 0.64 & 0.14 & 0.14 & 0.14 & 0.14 & 0.14 & 5.68 & 0.03 \\
CLIP-H & Base & 1.70 & 9.49 & 1.14 & 0.99 & 1.70 & 0.76 & --- & --- & --- & --- \\
\midrule
\multirow{3}{*}{Seq2Seq$^{*}$~\cite{anderson2018r2r}} & Base & 2.97 & 4.25 & 2.75 & 1.84 & 2.27 & 1.23 & 1.56 & 2.55 & 12.22 & 0.88 \\
 & HOVER &3.68 &5.38 &3.12 &2.12 &2.83 &1.61 &2.41 &3.68 &14.03 &1.27 \\
\rowcolor{black!5}
 & $\Delta$ & $+0.71$ & $+1.13$ & $+0.37$ & $+0.28$ & $+0.56$ & $+0.38$ & $+0.85$ & $+1.13$ & $+1.81$ & $+0.39$ \\
\multirow{3}{*}{AerialVLN$^{*}$~\cite{aerialvln}} & Base & 6.23 & 12.75 & 4.95 & 1.27 & 3.68 & 1.17 & 0.57 & 3.82 & 21.61 & 0.43 \\
 & HOVER &7.36 &14.45 &5.82 &2.27 &4.81 &1.29 &0.85 &4.53 &20.70 &0.39 \\
\rowcolor{black!5}
 & $\Delta$ & $+1.13$ & $+1.70$ & $+0.87$ & $+1.00$ & $+1.13$ & $+0.12$ & $+0.28$ & $+0.71$ & $-0.91$ & $-0.04$ \\
\multirow{3}{*}{NaVid$^{*}$~\cite{navid}} & Base & 6.52 & 12.04 & 4.92 & 3.54 & 5.67 & 3.46 & 3.68 & 5.67 & 30.29 & 2.98 \\
 & HOVER & \textbf{8.21} &13.29 &6.20 &4.39 &6.94 &3.88 &4.67 &6.51 &31.03 &3.54 \\
\rowcolor{black!5}
 & $\Delta$ & $+1.69$ & $+1.25$ & $+1.28$ & $+0.85$ & $+1.27$ & $+0.42$ & $+0.99$ & $+0.84$ & $+0.74$ & $+0.56$ \\
\multirow{3}{*}{IndoorUAV-Agent$^{*}$~\cite{indooruav}} & Base & --- & --- & --- & --- & --- & --- & 5.24 & 8.78 & 19.52 & 4.01 \\
 & HOVER & --- & --- & --- & --- & --- & --- &\textbf{5.53} &9.48 &21.17 &4.96 \\
\rowcolor{black!5}
 & $\Delta$ & --- & --- & --- & --- & --- & --- & $+0.29$ & $+0.70$ & $+1.65$ & $+0.95$ \\
\multirow{3}{*}{OpenFly-Agent$^{*}$~\cite{openfly}} & Base & 6.09 & 11.76 & 4.82 & 5.38 & 9.92 & 4.72 & 4.81 & 5.95 & 10.18 & 3.09 \\
 & HOVER &7.65 &14.61 &5.93 &\textbf{5.95} &10.62 &5.03 &5.24 &6.65 &13.58 &3.77 \\
\rowcolor{black!5}
 & $\Delta$ & $+1.56$ & $+2.85$ & $+1.11$ & $+0.57$ & $+0.70$ & $+0.31$ & $+0.43$ & $+0.70$ & $+3.40$ & $+0.68$ \\
\bottomrule
\end{tabularx}
\endgroup
\end{table*}

\subsection{Local Behavioral Diagnostics}
\label{sec:diagnostics}
We use two separate evaluation sets (Table~\ref{tab:taskresponse}). The local diagnostics in panel~(b) use 150 starts and 250 trials per model. The paired tests in panel~(a) use 80 starts and 240 trials per model (Sec.~\ref{sec:roleswitching}). Each trial allows up to 30 native actions. We retain early stops and collisions in the evaluation. The metrics use the averaging operator in Eq.~\eqref{eq:mean}. Let $\mathcal W_e$ denote the evaluation window of trial $e$.

\paragraph{Goal Acceptance Accuracy (GAA).}
Let $\mathcal E_C^+$ and $\mathcal E_I^+$ denote positive CatON and InsON trials. The legal object set $\mathcal V_e$ contains all eligible category instances for CatON and only the designated instance for InsON. The native resolver $\mathcal R_e(t)$ returns object IDs from the pre-action observation satisfying a surface distance of at most 1\,m, line of sight, and at least 5\% depth-consistent image support. With $a_{e,t}$ and $u_{e,t}$ as in Eq.~\eqref{eq:sr_osr},
\begin{equation}
\label{eq:gaa}
\begin{aligned}
g_e &= \mathbf 1\bigl[\exists t\in\mathcal W_e:\ a_{e,t}=\textsc{stop},\\
    &\qquad u_{e,t}=1,\ \mathcal R_e(t)\cap\mathcal V_e\ne\varnothing\bigr],\\[2pt]
\mathrm{GAA} &= 50\bigl[\mathcal A_{\mathcal E_C^+}(g)
               +\mathcal A_{\mathcal E_I^+}(g)\bigr].
\end{aligned}
\end{equation}
The two task conditions receive equal weight.

\paragraph{Distractor Departure Accuracy (DDA).}
For distractor trials $\mathcal E_D$, let $A$ be the current non-target object, $\delta_A(\mathbf x)$ its surface distance, and $\mathbf x_{e,t}$ a realized safe UAV position. Let $\chi_e^A=1$ if any executed \textsc{stop} occurs within distance $r$ of $A$ during $\mathcal W_e$. With $r=1$\,m, $\epsilon=0.05$\,m, and $\eta=0.25$\,m,
\begin{equation}
\label{eq:dda}
\begin{aligned}
d_e &= (1-\chi_e^A)\,\mathbf 1\bigl[\exists t\in\mathcal W_e:\\
    &\qquad \delta_A(\mathbf x_{e,t})>r+\epsilon,\\
    &\qquad \|\mathbf x_{e,t}-\mathbf x_{e,0}\|_2\ge\eta\bigr],\\[2pt]
\mathrm{DDA} &= 100\,\mathcal A_{\mathcal E_D}(d).
\end{aligned}
\end{equation}
Any safe departure direction is valid. Inaction and rotation alone earn no credit; reaching the designated target is not required.

\paragraph{Route Relation Accuracy (RRA).}
For each route fragment $e\in\mathcal E_R$ and passage $k\in\{1,2\}$, let $\tau_{e,k}$ be the first valid interpolated crossing time within $\mathcal W_e$, or $\infty$ if absent. A valid crossing follows the prescribed direction through the specified aperture, inset by 0.1\,m, with realized safe poses establishing 0.2\,m clearance on each side. Then
\begin{equation}
\label{eq:rra}
\begin{aligned}
r_{e,k} &= \mathbf 1[\tau_{e,k}<\infty],\\
r_e &= \tfrac12(r_{e,1}+r_{e,2}),\\[2pt]
\mathrm{RRA} &= 100\,\mathcal A_{\mathcal E_R}(r).
\end{aligned}
\end{equation}
Each completed passage receives credit independently of the other passage.

\paragraph{Order Accuracy (ORA).}
Using the same fragments and crossing times, ORA requires both passages to be completed in the prescribed order:
\begin{equation}
\label{eq:ora}
\begin{aligned}
o_e &= \mathbf 1[\tau_{e,1}<\tau_{e,2}<\infty],\\[2pt]
\mathrm{ORA} &= 100\,\mathcal A_{\mathcal E_R}(o).
\end{aligned}
\end{equation}
A missing passage or reversed order receives zero, so \mbox{$\mathrm{ORA}\le\mathrm{RRA}$}.

\subsection{Paired Object-Role Switching}
\label{sec:roleswitching}
We test whether the same object elicits acceptance or departure when its task role changes. Selection considers visual recognizability, distinguishable instance descriptions, and safe interaction and departure, independently of model performance. Pairs, instructions, initial poses, and scoring rules are fixed before evaluation.

At each start near object $A$ or $B$, three trials share the initial pose and observations: CatON requests the category, InsON specifies the current instance, and InsON specifies the other instance. All methods retain fixed weights and decoding settings, reset policy state for each trial, receive no expert trajectory, and execute at most 30 native actions.

\paragraph{Paired metrics.}
For each start $j\in\mathcal J$, let $c_j$, $i_j$, and $d_j$ indicate correct CatON acceptance, current-instance InsON acceptance, and other-instance InsON departure. Acceptance uses Eq.~\eqref{eq:gaa} with the current object as the required resolved instance; departure uses Eq.~\eqref{eq:dda}. The three individual accuracies reported in Table~\ref{tab:taskresponse}(a) are
\begin{equation}
\label{eq:role_individual}
\begin{aligned}
\mathrm{Acc}_{C}&=100\,\mathcal A_{\mathcal J}(c),\\
\mathrm{Acc}_{I}&=100\,\mathcal A_{\mathcal J}(i),\\
\mathrm{Acc}_{D}&=100\,\mathcal A_{\mathcal J}(d).
\end{aligned}
\end{equation}
Paired behavioral consistency (PBC) requires category acceptance and other-instance departure at the same start. The primary metric, All three correct, also requires current-instance acceptance:
\begin{equation}
\label{eq:role_joint}
\begin{aligned}
\mathrm{PBC}&=100\,\mathcal A_{\mathcal J}(c_jd_j),\\
\mathrm{AllThree}&=100\,\mathcal A_{\mathcal J}(c_ji_jd_j).
\end{aligned}
\end{equation}

Requiring current-instance acceptance prevents a policy that always continues flying in InsON from satisfying all three conditions. We report the individual accuracies, PBC, and joint correctness together in Table~\ref{tab:taskresponse}(a).

\begin{table*}[t]
\begingroup
\small
\setlength{\tabcolsep}{2.0pt}
\renewcommand{\arraystretch}{1.08}
\caption{\textbf{Zero-shot navigation} (\%, $\uparrow$). Bold marks the highest SR per task within each model family.}
\label{tab:zeroshotnavigation}
\begin{tabularx}{\textwidth}{@{}L{.27\textwidth}*{10}{Y}@{}}
\toprule
\multirow{2}{*}{Model} & \multicolumn{3}{c}{CatON} & \multicolumn{3}{c}{InsON} & \multicolumn{4}{c}{RfVLN} \\
\cmidrule(lr){2-4}\cmidrule(lr){5-7}\cmidrule(l){8-11}
 & SR$\uparrow$ & OSR$\uparrow$ & SPL$\uparrow$ & SR$\uparrow$ & OSR$\uparrow$ & SPL$\uparrow$ & SR$\uparrow$ & OSR$\uparrow$ & nDTW$\uparrow$ & SDTW$\uparrow$ \\
\midrule
\multicolumn{11}{c}{\textit{Qwen family}} \\
Qwen3-VL-2B-Instruct~\cite{zs_qwen} & 1.13 & 1.98 & 0.86 & 0.00 & 0.00 & 0.00 & 1.13 & 4.11 & 4.57 & 0.13 \\
Qwen3-VL-4B-Instruct~\cite{zs_qwen} & 10.06 & 21.95 & 4.15 & 1.84 & 3.12 & 1.79 & 1.84 & 11.05 & 1.99 & 0.24 \\
Qwen3-VL-8B-Instruct~\cite{zs_qwen} & 10.06 & 17.99 & 5.45 & 1.56 & 2.69 & 1.26 & 2.27 & 8.36 & 3.08 & 0.22 \\
Qwen3.5-35B-A3B~\cite{zs_qwen35} & \textbf{17.99} & 23.94 & 11.36 & \textbf{3.68} & 6.37 & 3.08 & \textbf{3.82} & 5.38 & 8.29 & 2.90 \\
Qwen3.8-27B~\cite{zs_qwen38} & 12.04 & 16.15 & 7.98 & 1.84 & 2.12 & 0.81 & 1.84 & 2.69 & 6.94 & 0.61 \\
\midrule
\multicolumn{11}{c}{\textit{GPT family}} \\
GPT-6.1 Terra~\cite{openai2026gpt61terra} &34.70 &35.83 &24.21 &13.88 &14.87 &11.76 &15.30 &16.15 &15.32 &6.43 \\
GPT-6.1 Sol~\cite{openai2026gpt61sol} & 38.95 & 41.93 & 27.64 & 17.13 & 19.40 & 12.03 & 17.85 & 24.50 & 16.90 & 7.85 \\
GPT-6 Astra~\cite{openai2026gpt6astra} & \textbf{40.51} & 42.35 & 31.40 & \textbf{33.28} & 35.55 & 26.61 & \textbf{35.27} & 36.26 & 31.67 & 21.03 \\
\bottomrule
\end{tabularx}
\endgroup
\end{table*}

\subsection{Point Grounding on Expert Trajectories}
\label{sec:grounding}
We evaluate description-conditioned point grounding on expert trajectories using frozen backbones. PointAcc extends the Pointing Game criterion to observed 3D points~\cite{zhang2016excitation}. For query $i$, let $\mathcal V_i$ index valid body-frame points $\mathbf p^B_{i,j}$ with readout scores $s_{i,j}$. When $\mathcal V_i\ne\varnothing$, the highest-scoring point is transformed to world coordinates by the UAV pose $(\mathbf R_i,\mathbf t_i)$:
\begin{equation}
\label{eq:point_selection}
\begin{aligned}
\hat j_i&=\arg\max_{j\in\mathcal V_i}s_{i,j},\\
\hat{\mathbf p}_i^W&=\mathbf R_i\mathbf p^B_{i,\hat j_i}+\mathbf t_i.
\end{aligned}
\end{equation}
For the source box $[\mathbf b_i^{\min},\mathbf b_i^{\max}]$, define
\begin{equation}
\label{eq:point_hit}
h_i=\begin{cases}
\mathbf 1[\mathbf b_i^{\min}\preceq\hat{\mathbf p}_i^W
\preceq\mathbf b_i^{\max}],&\mathcal V_i\ne\varnothing,\\
0,&\mathcal V_i=\varnothing.
\end{cases}
\end{equation}
The inequalities apply to all three coordinates, including the box boundary. For grounding queries $\mathcal Q$,
\begin{equation}
\label{eq:pointacc}
\mathrm{PointAcc}=100\,\mathcal A_{\mathcal Q}(h).
\end{equation}
Each query receives equal weight. Missing predictions and predictions outside the source box contribute zero. Scores are computed separately for queries from CatON, InsON, and RfVLN.


\begin{table*}[t]
\caption{\textbf{Task-dependent behavior} (\%, $\uparrow$). In (a), the two InsON trials request the current instance (accept) or the other instance (depart). PBC requires CatON acceptance and InsON departure at the same start. All three also requires current-instance acceptance. Panel (b) uses a separate evaluation set. $^{\dagger}$ marks fine-tuned backbones with HOVER.}
\label{tab:taskresponse}
\small\centering
\renewcommand{\arraystretch}{1.08}
\setlength{\tabcolsep}{2pt}
\begin{tabularx}{\linewidth}{@{}L{.174\linewidth}*{9}{Y}@{}}
\toprule
 & \multicolumn{5}{c}{\textit{(a) Paired role switching}} & \multicolumn{4}{c}{\textit{(b) Local diagnostics}}\\
\cmidrule(lr){2-6}\cmidrule(l){7-10}
Model & \tbh{CatON\\accept} & \tbh{InsON\\accept} & \tbh{InsON\\depart} & PBC & \tbh{All three\\correct} & GAA & DDA & RRA & ORA\\
\midrule
Seq2Seq$^{\dagger}$ & 97.50 & 45.00 & 30.00 & 30.00 & 6.25 & 95.00 & 10.00 & 11.00 & 0.00 \\
AerialVLN$^{\dagger}$ & 72.50 & 45.00 & 28.75 & 20.00 & 6.25 & 85.00 & 14.00 & 35.00 & 2.00 \\
NaVid$^{\dagger}$ & 96.25 & 47.50 & 38.75 & 38.75 & 16.25 & 94.00 & 10.00 & 35.00 & 4.00 \\
OpenFly-Agent$^{\dagger}$ & 75.00 & 85.00 & 30.00 & 23.75 & 13.75 & 88.00 & 16.00 & 27.00 & 4.00 \\
\bottomrule
\end{tabularx}
\end{table*}

\section{Results and Analysis}
\label{sec:results}
\subsection{Closed-Loop Navigation}
\label{sec:triuav-nav}

We first evaluate the five fine-tuned navigation baselines against their HOVER-enhanced counterparts on unseen test scenes. Table~\ref{tab:navigation} shows that HOVER improves SR across all 13 backbone-task combinations, yielding gains from +0.28 to +1.69 percentage points (pp). Peak success rates reach 8.21\% on CatON (NaVid), 5.95\% on InsON (OpenFly-Agent), and 5.53\% on RfVLN (IndoorUAV-Agent). These consistent improvements demonstrate that spatial evidence retrieval benefits diverse policy architectures under shifting task objectives.

\subsection{Zero-Shot Navigation}
\label{sec:zeroshot}
Table~\ref{tab:zeroshotnavigation} reports results for five open-source Qwen models~\cite{zs_qwen,zs_qwen35,zs_qwen38} and three GPT models~\cite{openai2026gpt61terra,openai2026gpt61sol,openai2026gpt6astra}. We evaluate them without task-specific fine-tuning using the same metrics as in Table~\ref{tab:navigation} (Sec.~\ref{sec:metrics}).

Among the five Qwen models, Qwen3.5-35B-A3B achieves the highest SR on all three tasks, with 17.99\% on CatON, 3.68\% on InsON, and 3.82\% on RfVLN. CatON SR generally increases with parameter count. For example, Qwen3-VL-4B raises CatON SR from 1.13\% for Qwen3-VL-2B to 10.06\%. Across the Qwen models, success rates on InsON and RfVLN remain lower than on CatON.

The tested GPT models achieve higher SR on all three tasks than the Qwen models and the backbones in Table~\ref{tab:navigation}. GPT-6 Astra reaches 40.51\%, 33.28\%, and 35.27\% on CatON, InsON, and RfVLN, respectively. Even at these success rates, most episodes end unsuccessfully. The behavioral tests below examine which decisions pose difficulties for navigation policies.

\begin{figure*}[t]
\centering
\includegraphics[width=\linewidth]{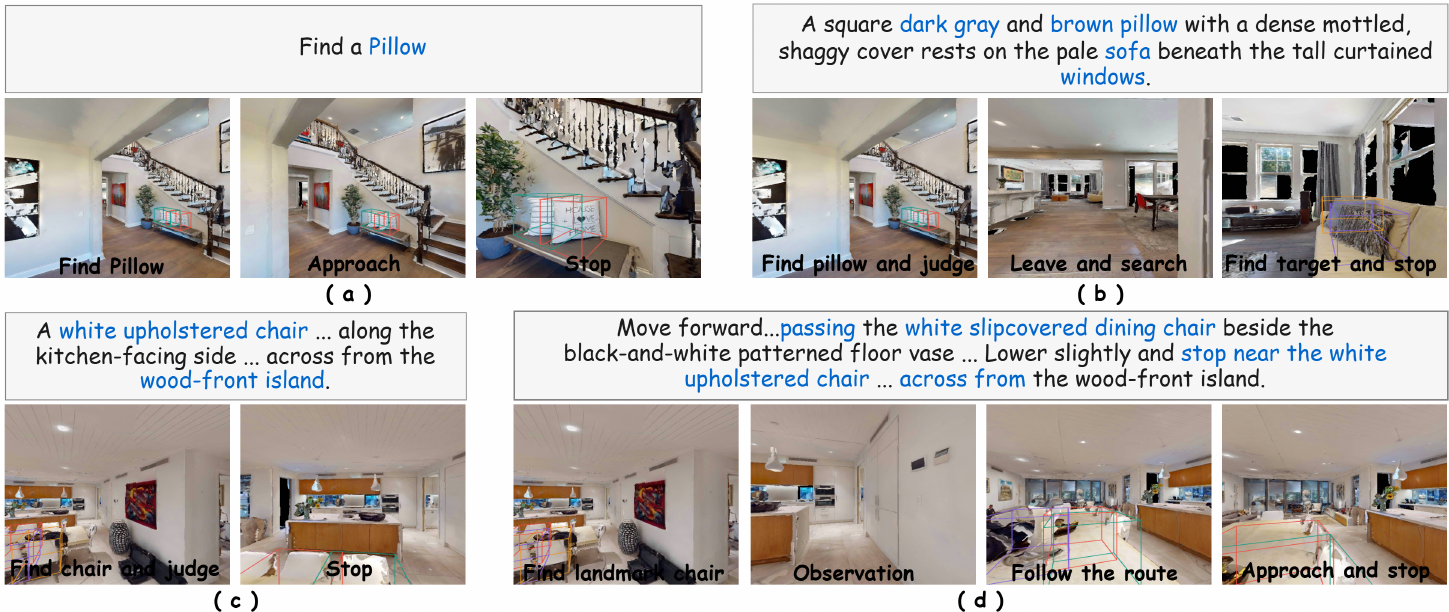}
\caption{\textbf{Task-dependent navigation behaviors} of NaVid$^{\dagger}$. (a,b) CatON accepts a pillow beneath the stairs, whereas InsON leaves it and proceeds to the described pillow on the sofa. (c,d) InsON approaches the specified chair directly, while RfVLN follows the instructed route toward the same endpoint.}
\label{fig:taskchangecases}
\end{figure*}

\subsection{Task-Dependent Behavioral Evaluation}
\label{sec:behavior}
We evaluate four backbones with HOVER under matched initial poses and views. Sections~\ref{sec:diagnostics} and~\ref{sec:roleswitching} define the local and paired tests.

\paragraph{Paired object-role switching.}
Table~\ref{tab:taskresponse}(a) shows how accuracy changes as we add requirements at the same start. Category acceptance ranges from 72.50\% to 97.50\%. Requiring departure when InsON specifies the other instance reduces joint accuracy to 20.00--38.75\% (PBC). Requiring acceptance of the current instance as well reduces it to 6.25--16.25\%.
For example, NaVid$^{\dagger}$ accepts 96.25\% of valid category goals, scores 38.75\% on PBC, and handles all three conditions correctly at only 16.25\% of starts.

\paragraph{Goal acceptance and distractor departure.}
In Table~\ref{tab:taskresponse}(b), backbones achieve high Goal Acceptance (GAA 85.00--95.00\%) but low Distractor Departure (DDA 10.00--16.00\%). Since DDA measures safe departure without requiring final goal arrival, this deficit reflects an active failure to leave non-target objects. Consequently, agents can stop near recognizable items but fail to move away from them when finer instance descriptions invalidate them as targets. Fig.~\ref{fig:taskchangecases}(a,b) also illustrates this contrast. NaVid$^{\dagger}$ stops at a pillow beneath the stairs under CatON, but correctly leaves it under InsON to find the described pillow on the sofa.
\paragraph{Route relations and order.}
For trajectory constraints, Table~\ref{tab:taskresponse}(b) shows moderate Route Relation Accuracy (RRA 11.00--35.00\%) but near-zero Order Accuracy (ORA 0.00--4.00\%). While NaVid$^{\dagger}$ and AerialVLN$^{\dagger}$ negotiate isolated apertures (35.00\%), they rarely traverse consecutive passages in the specified sequence. This discrepancy indicates that sequential failure stems primarily from poor temporal ordering of sub-instructions rather than basic obstacle negotiation. Figure~\ref{fig:taskchangecases}(c,d) illustrates how RfVLN requires a policy to visit intermediate landmarks in order on the way to the goal.

\begin{table}[t]
\begingroup
\small
\setlength{\tabcolsep}{1.1pt}
\renewcommand{\arraystretch}{1.665}
\caption{\textbf{Point grounding} (PointAcc, \%, $\uparrow$). A hit requires the top-scoring 3D point to lie inside the target box.}
\label{tab:processgrounding}
\begin{tabularx}{\linewidth}{@{}L{.52\linewidth}*{3}{Y}@{}}
\toprule
Model & CatON & InsON & RfVLN \\
\midrule
Seq2Seq$^{\dagger}$ & 2.20 & 1.85 & 6.56 \\
AerialVLN$^{\dagger}$ & 10.51 & 6.04 & 18.39 \\
NaVid$^{\dagger}$ & 13.34 & 19.65 & 38.24 \\
OpenFly-Agent$^{\dagger}$ & 10.72 & 12.16 & 34.10 \\
IndoorUAV-Agent$^{\dagger}$ & --- & --- & 35.08 \\
\bottomrule\end{tabularx}
\endgroup
\end{table}

\subsection{Object Grounding and Navigation}
\label{sec:process_grounding}
While aerial grounding benchmarks focus on static viewpoints~\cite{liu2025aerialvg,zhang2026spatialsky}, embodied navigation requires persistent 3D localization along dynamic flight trajectories. Leveraging our trajectory-aligned annotations (Sec.~\ref{sec:language_associations}), we probe description-conditioned 3D point grounding across expert paths using frozen backbones (Sec.~\ref{sec:grounding}, Table~\ref{tab:processgrounding}). Among all models, NaVid$^{\dagger}$ achieves the highest PointAcc across CatON (13.34\%), InsON (19.65\%), and RfVLN (38.24\%).

Crucially, model rankings in 3D visual grounding do not correlate directly with navigation success. OpenFly-Agent$^{\dagger}$ surpasses NaVid$^{\dagger}$ in InsON SR (5.95\% vs. 4.39\%), while IndoorUAV-Agent$^{\dagger}$ leads RfVLN SR (5.53\% vs. 4.67\%) despite lower PointAcc (35.08\% vs. 38.24\%). This divergence demonstrates that superior object localization does not inherently translate into better flight decisions. Successful aerial navigation fundamentally demands bridging the gap between passive spatial grounding and active, task-conditioned flight execution.

\begin{table}[t]
\begingroup
\small
\setlength{\tabcolsep}{1.0pt}
\renewcommand{\arraystretch}{1.06}
\caption{\textbf{HOVER ablations on NaVid} (SR, \%, $\uparrow$). Each w/o row removes one component from NaVid$^{\dagger}$.}
\label{tab:agentablation}
\begin{tabularx}{\linewidth}{@{}L{.52\linewidth}*{3}{Y}@{}}
\toprule
Variant & CatON & InsON & RfVLN \\
\midrule
Base & 6.52 & 3.54 & 3.68 \\
NaVid$^{\dagger}$ & 8.21 & 4.39 & 4.67 \\
\midrule
w/o LiDAR & 6.80 & 3.26 & 3.82 \\
w/o LiDAR-exclusive Queries & 7.51 & 4.11 & 4.25 \\
w/o RGB--Geometry Fusion & 6.94 & 3.82 & 2.97 \\
w/o History Conditioning & 6.08 & 3.40 & 3.40 \\
w/o Instruction Conditioning & 5.95 & 3.26 & 1.70 \\
w/o Support-aware Adapter & 7.51 & 3.82 & 4.25 \\
\bottomrule
\end{tabularx}
\endgroup
\end{table}

\subsection{HOVER Component Ablations}
\label{sec:ablation}
We use the same training and execution settings for all variants in Table~\ref{tab:agentablation} (Sec.~\ref{sec:training}). Adding HOVER to NaVid raises SR by 1.69, 0.85, and 0.99~pp on CatON, InsON, and RfVLN, respectively.

Removing LiDAR reduces SR by 1.41, 1.13, and 0.85~pp. Keeping the scans but removing the LiDAR-exclusive queries yields smaller drops of 0.70, 0.28, and 0.42~pp. The RGB--geometry fusion and support-aware adapter ablations test how the model aligns appearance with geometry and integrates the retrieved evidence into backbone features.

History conditioning incorporates past observations and motion. Instruction conditioning supplies task language. Removing these components individually reduces CatON SR by 2.13 and 2.26~pp, respectively. The effect varies by task. InsON is more sensitive to removing LiDAR than to removing history conditioning (1.13 vs.\ 0.99~pp). For RfVLN, removing instruction conditioning costs 2.97~pp, compared with 0.85~pp for LiDAR. Panoramic geometry and task conditioning thus play complementary roles.

\section{Limitations}
\label{sec:limitations}
TriNav-UAV counts a stop as successful only if the UAV is within 1.0\,m of the target surface and the target occupies at least 5\% of the front-view image. This joint criterion may partly explain the low success rates in indoor scenes, where a UAV can stop close to a target hidden behind a wall or reach the correct room without bringing the target into view. We evaluate TriNav-UAV in simulated indoor environments. The results leave open how well the policies transfer to real flights, where drones must combine language grounding and long-horizon planning with precise vertical motion and obstacle avoidance in confined spaces. Future work will refine the diagnostic protocols and extend validation to more diverse scenes and real-world settings.

\section{Conclusion}
\label{sec:conclusion}
We introduce TriNav-UAV, a task-paired benchmark that shifts indoor Aerial VLN evaluation from isolated tasks toward verifying task-dependent behavior. By pairing the three tasks under matched scenes and initial poses, TriNav-UAV bridges task semantics, visual grounding, and navigation execution through synchronized multimodal observations. We further propose HOVER, which derives history- and task-conditioned spatial evidence priors from complementary observations to guide existing navigation backbones. Experiments demonstrate consistent navigation success gains with HOVER, while revealing pronounced gaps among valid-goal acceptance, departure from distractors, and ordered route execution. Overall, TriNav-UAV provides a unified basis for studying task-appropriate navigation behavior under changing task requirements.


\begingroup
\phantomsection
\pdfbookmark[1]{References}{references}
\renewcommand{\bibfont}{\fontsize{8.7}{10.4}\selectfont}
\AddToHook{cmd/thebibliography/after}{\setlength{\rightskip}{0pt plus 1.1em}}
\bibliographystyle{ieeenat_fullname}
\bibliography{references}
\endgroup
\end{document}